\pdfoutput=1

\documentclass[conference]{IEEEtran}

\usepackage{times}
\usepackage[numbers]{natbib}
\usepackage{multicol}

\usepackage{amssymb}
\usepackage{graphicx}
\usepackage{amsmath}
\usepackage{algpseudocode}
\usepackage{algorithm}
\usepackage{bm}
\usepackage{multirow}
\usepackage{booktabs}
\usepackage{siunitx}
\usepackage{tabularx}
\usepackage{makecell}
\usepackage[table]{xcolor}
\usepackage{subcaption}

\usepackage{float}
\usepackage{comment}
\usepackage{pifont}

\usepackage[bookmarks=true]{hyperref}

\title{Learning Vacancy Flow Fields for Clearance-Aware Online 3D Navigation with Directional Continuity}

\author{
    Lu-Ching Wang,
    Ying-Sheng Luo,
    Sicong Pan,
    Jeng-Lin Li,
    and
    Maren Bennewitz
}

\begin{document}

\maketitle

\begin{abstract}


Online robot navigation in complex 3D environments requires sufficient obstacle clearance while maintaining directional continuity for reliable motion execution. 
In this paper, we introduce Vacancy Flow, a navigation-specific reformulation of the Navier--Stokes equations that favors spatially open routes by treating free space as a distributed flow source and the navigation goal as a common sink.
To overcome the computational cost of numerical flow generation, we propose the Vacancy Flow Network (VacFlow-Net), a geometry-conditioned neural framework trained on numerically generated Vacancy Flow fields.
The learned fields provide spatially distributed navigation guidance, supporting both global planning through field integration and reactive local control through direct velocity queries.
Experiments on previously unseen environments demonstrate improved obstacle clearance with comparable local directional changes and substantially reduced field computation time.

\end{abstract}

\IEEEpeerreviewmaketitle


\section{Introduction}
\label{sec:introduction}

Online robot navigation in complex 3D environments requires more than finding collision-free paths.
Sufficient obstacle clearance is important for accommodating the physical dimensions of the robot and improving robustness against perception uncertainties and control errors.
At the same time, maintaining directional continuity helps avoid abrupt changes in commanded motion.
These properties are particularly important for legged robots traversing uneven terrain, where whole-body maneuvering requires sufficient spatial margin.

To achieve clearance-aware navigation while maintaining directional continuity, existing approaches have explored both trajectory optimization and vector field-based methods.
Trajectory optimization provides a straightforward framework by explicitly incorporating motion smoothness and obstacle clearance into planning objectives~\cite{krusi2017driving,gao2019flying}.
In contrast, vector field-based methods encode navigation guidance throughout the free space rather than generating individual trajectories.
Such spatially distributed guidance supports both global trajectory generation through field integration and reactive local control through direct velocity queries.
Moreover, a goal-conditioned navigation field can be shared across different starting positions and potentially reused by multiple robots navigating toward a common goal.
These properties make vector fields an attractive representation for online robot navigation.

\begin{figure}[t]
    \centering
    \includegraphics[width=0.95\linewidth]{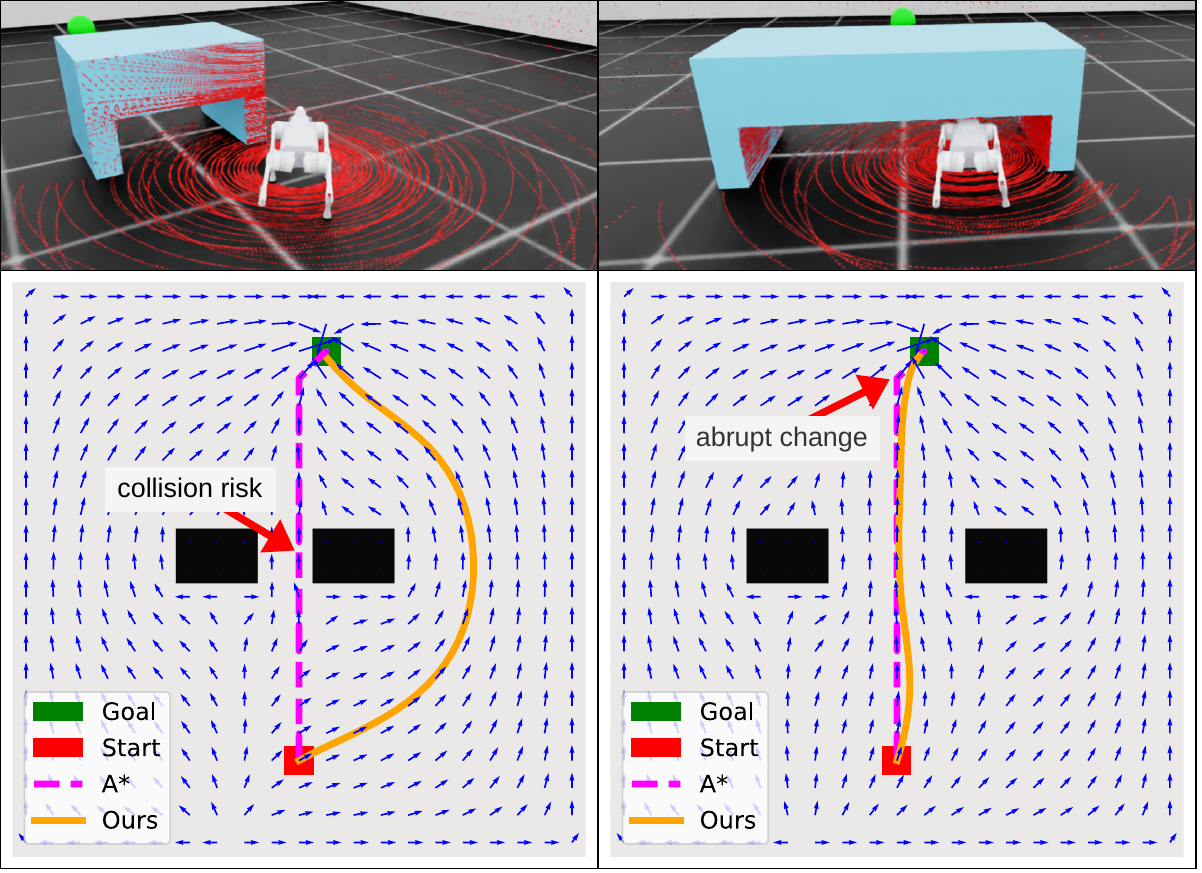}
\caption{Vacancy Flow provides clearance-aware navigation guidance while promoting directional continuity.
The resulting flow field favors a detour around passages with limited clearance (left) and direct traversal through sufficiently open passages with gradual directional changes (right).
For visualization clarity, the bottom row shows horizontal slices of the 3D navigation fields, omitting the overhead obstacle structures.}
    \label{fig:teaser}
    \vspace{-0.6cm}
\end{figure}

Existing navigation fields have been constructed using various mathematical and physical principles, including artificial potential fields \cite{khatib1985realtime}, heat conduction \cite{wan2024thermal}, and the Eikonal equation \cite{putz2021continuous}.
While these formulations provide goal-directed navigation guidance, promoting obstacle clearance while maintaining directional continuity often requires additional field tuning or trajectory shaping.
Inspired by natural physical phenomena, fluid dynamics \cite{lau2015fluid,song2026navierstokes} offers an alternative foundation for generating navigation guidance.
Inertia and viscosity naturally promote gradual changes in motion direction, while pressure mediates flow interactions with the surrounding geometry.
However, conventional fluid models are not explicitly designed to favor spatially open navigation routes.
To address this limitation, we introduce Vacancy Flow, a navigation-specific reformulation of the Navier–Stokes equations \cite{batchelor1967introduction}.
In this formulation, free space acts as a distributed flow source, while the navigation goal serves as a common sink.
The formulation is designed to favor spatially open routes through distributed flow generation while promoting directional continuity through the underlying fluid dynamics, without explicit trajectory optimization.
Moreover, continuous field-based guidance enables clearance-aware navigation at a sub-grid scale without requiring a finer environmental representation.
Fig.~\ref{fig:teaser} illustrates how the resulting navigation guidance adapts to passages with different levels of obstacle clearance.

Despite its desirable navigation properties, the applicability of Vacancy Flow is limited by the computational cost of numerically solving the partial differential equations (PDEs), particularly in 3D environments.
In online navigation, changes in environmental geometry or goal locations require repeated field computations, hindering real-time deployment.
Recent advances in physics-informed learning have demonstrated the efficiency of learning the Eikonal equation for motion planning~\cite{ni2023progressive}.
Inspired by these developments, we formulate Vacancy Flow generation as a geometry-conditioned learning problem, using numerically generated flow fields as supervision.
To the best of our knowledge, this is the first work to directly learn navigation-specific Navier--Stokes-based velocity fields from 3D environmental geometry for clearance-aware online robot navigation while promoting directional continuity.

Building upon this learning formulation, we propose the Vacancy Flow Network (VacFlow-Net), a geometry-conditioned neural network for efficient prediction of Vacancy Flow fields.
The network employs a U-Net-based architecture to extract spatial features from local 3D geometric observations and capture the relationship between environmental geometry, goal locations, and navigation velocities.
To facilitate generalization to unseen environments, we construct a diverse training dataset encompassing various terrain geometries and obstacle configurations. 
The main contributions are summarized as follows:
\begin{itemize}
    \item \textbf{Vacancy Flow:} A navigation-specific reformulation of the Navier--Stokes equations that favors spatially open routes while promoting directional continuity.

    \item \textbf{Flow Learning:} A geometry-conditioned learning formulation that amortizes numerical flow computations for online navigation.

    \item \textbf{VacFlow-Net:} A neural framework supporting global planning and reactive local control in unseen 3D environments.
\end{itemize}
\section{Related Work}

\subsection{Optimization-Based Geometry to Trajectories / Actions}

Trajectory optimization generates online trajectories from geometric observations by minimizing costs such as jerk, curvature, and path length subject to safety and kinodynamic constraints \cite{krusi2017driving,gao2019flying}.
End-to-end learning approaches \cite{han2025neupan,marino2024multi} extract geometric features from point clouds for downstream optimization (QP or MPC), while reinforcement learning \cite{xu2025flying} directly maps point clouds to control actions.
These methods typically generate individual trajectories or actions rather than spatially distributed navigation guidance that can be queried from different starting positions.

\subsection{Physics-Informed Geometry to Vector Fields}

\textbf{Artificial Potential Fields (APF):} APF \cite{khatib1985realtime} provides reactive navigation guidance through goal attraction and obstacle repulsion, but can suffer from local minima in complex environments.
Extensions explore alternative field formulations and navigation strategies \cite{lau2015fluid,fluidmechanics2014,yan2024auv,golan2017online}, including optimization-based local motion planning \cite{alhaddad2024neural}.

\textbf{Heat Transfer}: Heat transfer-based approaches model obstacles as thermal insulators and free space as a thermal conductor, deriving navigation guidance from temperature fields \cite{golan2017online,topology2019,do2022heat,wan2024thermal}.
Heat-based representations have also been explored for searching complex environments \cite{hedac2026} and navigation on manifolds \cite{chen2026heatflow}.
However, heat conduction describes scalar field diffusion without explicitly modeling momentum transport or inertia.

\textbf{Fluid Dynamics}: Fluid dynamics provides a physical formulation for continuous navigation guidance, typically modeling the robot as a flow source and the goal as a sink.
Existing methods combine 2D vector fields with modified APF \cite{fluidmechanics2014,yan2024auv}, while \cite{lau2015fluid} extends fluid-based planning to 3D with dynamic spherical obstacle avoidance.
Virtual tube planning \cite{song2026navierstokes} further exploits spatially distributed guidance by allowing swarm robots to switch between neighboring streamlines.
These approaches demonstrate the potential of fluid-based navigation, but often rely on specific geometric assumptions or localized flow sources.
Moreover, numerical flow computation becomes increasingly expensive as the dimensionality and spatial scale increase.

\textbf{Eikonal Equation}: The Eikonal equation describes distance or travel-time fields from which continuous navigation directions can be derived.
The Fast Marching Method has been employed to construct navigation fields on 3D triangular meshes \cite{putz2021continuous}.
Unlike fluid dynamics, Eikonal-based formulations primarily encode travel costs without explicitly modeling momentum transport or viscous diffusion.

\subsection{Physics-Informed Learning from Geometry}

Learning-based approaches offer an alternative to computationally expensive numerical field generation.
Physics-Informed Neural Networks (PINNs) have been employed to learn Eikonal-based fields for high-dimensional manipulator planning \cite{ni2023progressive,ntfields2023}, while reinforcement learning has been explored for velocity field prediction in time-varying environments \cite{zhang2025efficient}.
Building on these developments, VacFlow-Net learns to predict spatially distributed velocity fields from environmental geometry and goal positions using numerically generated Vacancy Flow fields as supervision.

\section{Vacancy Flow Formulation}
\label{sec:vacflow_formulation}

\setlength{\abovedisplayskip}{5pt}
\setlength{\belowdisplayskip}{5pt}
\setlength{\abovedisplayshortskip}{3pt}
\setlength{\belowdisplayshortskip}{3pt}
\setlength{\jot}{2pt}

\begin{figure*}[t]
    \centering
    \includegraphics[width=1.0\linewidth]{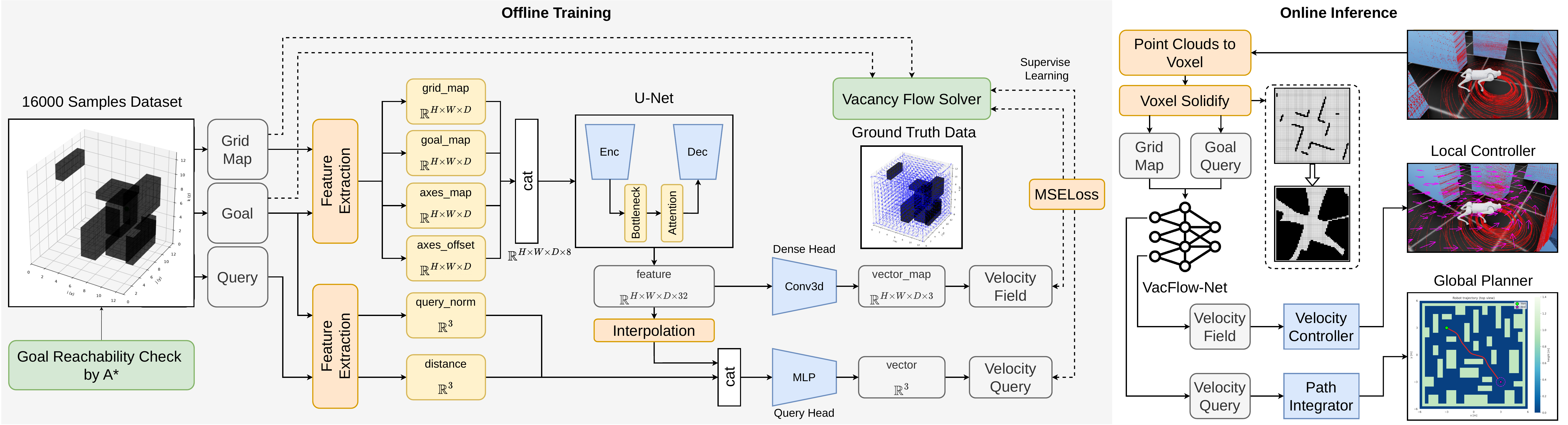}
    \caption{Overview of VacFlow-Net.
Left: During offline training, a geometry-conditioned U-Net with two prediction heads learns dense velocity fields and continuous velocity queries under supervision from the numerical Vacancy Flow solver.
Right: During online inference, VacFlow-Net processes voxelized point cloud observations and goal information, supporting reactive local control through dense field prediction and global planning through continuous field integration.}
    \label{fig:overview}
    \vspace{-0.6cm}
\end{figure*}

\begin{figure}[t]
    \centering
    \begin{subfigure}[b]{0.32\linewidth}
        \centering
        \includegraphics[width=\linewidth]{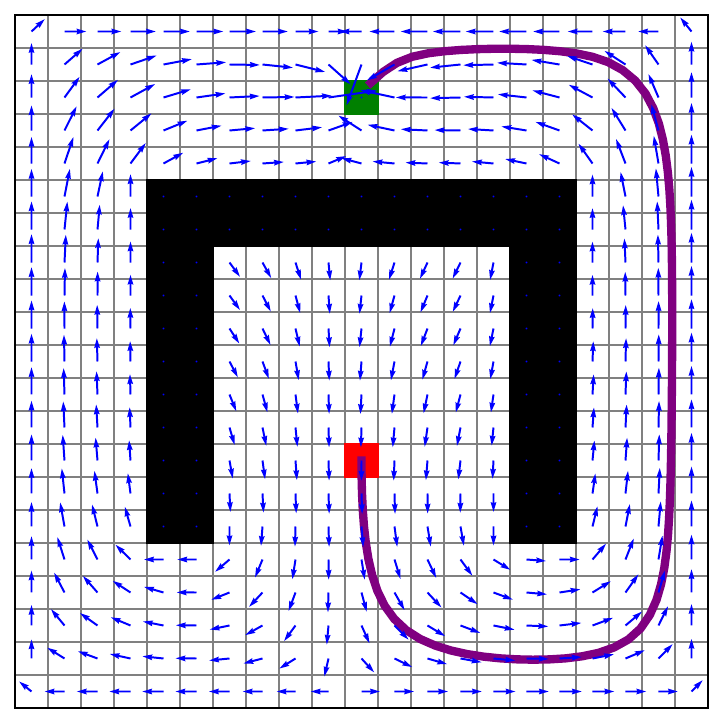}
        \caption{Closed passage.}
        \label{fig:vacancy_flow_a}
    \end{subfigure}
    \hfill
    \begin{subfigure}[b]{0.32\linewidth}
        \centering
        \includegraphics[width=\linewidth]{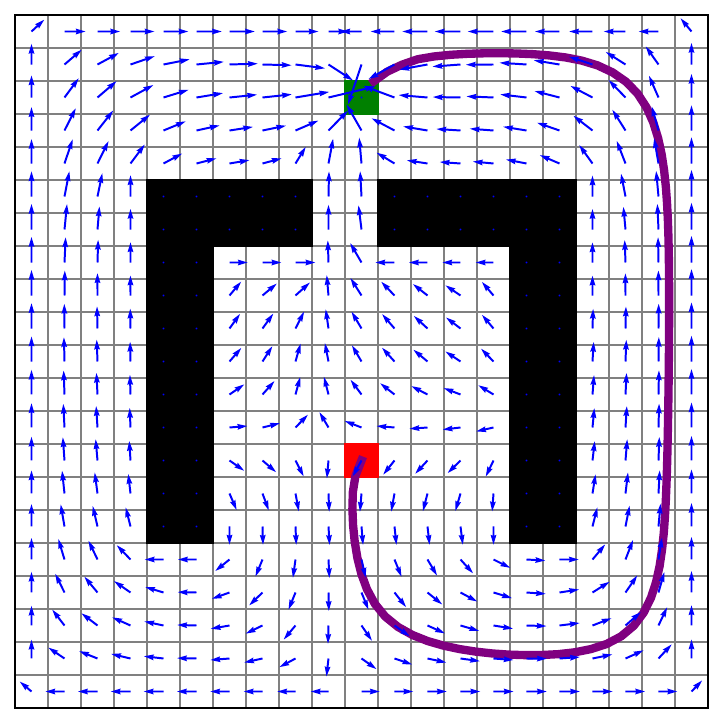}
        \caption{Narrow passage.}
        \label{fig:vacancy_flow_b}
    \end{subfigure}
    \hfill
    \begin{subfigure}[b]{0.32\linewidth}
        \centering
        \includegraphics[width=\linewidth]{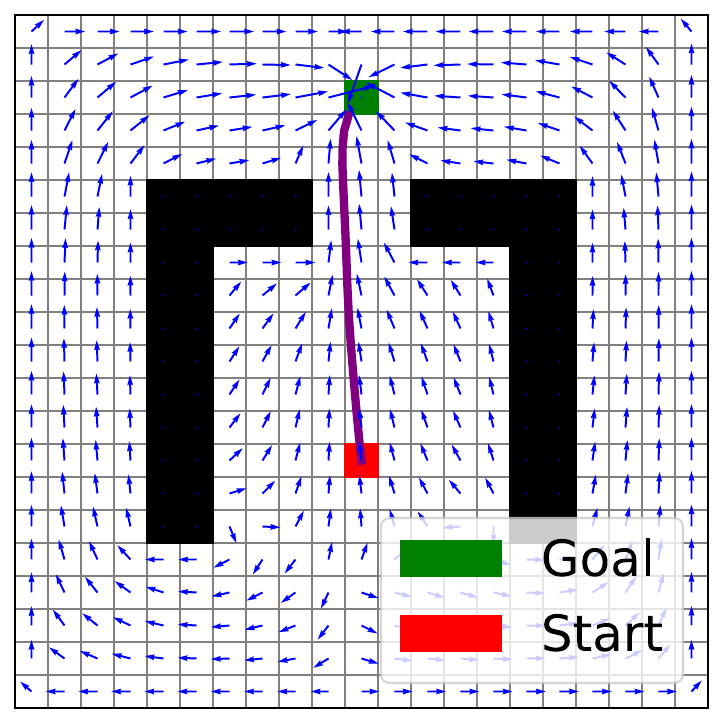}
        \caption{Wide passage.}
        \label{fig:vacancy_flow_c}
    \end{subfigure}

    \caption{Illustration of geometry-dependent path selection in Vacancy Flow under different passage openings.
    Although a geometrically feasible passage exists in Fig.~\ref{fig:vacancy_flow_b}, Vacancy Flow favors a more spatially open route rather than the shortest path.
As the passage becomes wider, the resulting flow field naturally favors direct traversal, as shown in Fig.~\ref{fig:vacancy_flow_c}.
}
    \label{fig:vacancy_flow}
    \vspace{-0.6cm}
\end{figure}


Let $\Omega \subset \mathbb{R}^3$ denote the 3D workspace. The environment is represented by a binary occupancy map $\mathcal{M}: \Omega \rightarrow \{0,1\}$, where zero and one denote free and occupied space, respectively. The free-space domain is defined as
\begin{equation} \
    \Omega_f =
    \left\{
    \mathbf{x}\in\Omega \mid
    \mathcal{M}(\mathbf{x})=0
    \right\},
\end{equation}
where $\mathbf{x}\in\mathbb{R}^3$ denotes a spatial position in the occupancy map.
We define navigation guidance as a continuous velocity field $\mathbf{u}: \Omega_f \rightarrow \mathbb{R}^3$, where $\mathbf{u}(\mathbf{x})$ specifies the desired navigation direction and velocity at position $\mathbf{x}\in\Omega_f$.
Given a target position $\mathbf{g}\in\mathbb{R}^3$, the geometry-informed navigation field is formulated as
\begin{equation} 
    \mathbf{u}(\mathbf{x})
    =
    f(\mathcal{M},\mathbf{g},\mathbf{x}).
\end{equation}



\subsection{Fluid-Inspired Vacancy Flow}

To generate navigational velocity fields, we employ the Navier--Stokes equations~\cite{batchelor1967introduction} as the mathematical foundation of our numerical solver:
\begin{equation} 
    \frac{\partial{\mathbf{u}}}{\partial{t}}=-(\mathbf{u}\cdot\nabla)\mathbf{u}-\frac{1}{\rho}\nabla p+\nu\nabla^2\mathbf{u}+\mathbf{f},
    \label{eq:ns_continuity}
\end{equation}
where $\mathbf{u}(\mathbf{x},t)\in\mathbb{R}^3$ is the velocity at spatial position $\mathbf{x}\in\Omega_f$ and time $t$, $p(\mathbf{x},t)$ is the pressure, $\rho$ is the fluid density, $\nu$ is the kinematic viscosity, and $\mathbf{f}\in\mathbb{R}^3$ denotes the external force.
In this work, we set the external force $\mathbf{f}$ to zero to allow navigation guidance to emerge solely from the underlying Vacancy Flow dynamics without hand-designed forces.

We solve the partial differential equation (PDE) using operator splitting, separating velocity evolution into advection, diffusion, and pressure-projection steps. Let $\mathbf{u}_k$ denote the velocity field at time step $k$, with a time-step size of $\Delta t$.


\subsubsection{Advection}

The advection term describes the transport of velocity by the flow itself, accounting for inertial effects:
\begin{equation} 
    \frac{\partial \mathbf{u}}{\partial t}=-(\mathbf{u}\cdot\nabla)\mathbf{u}.
    \label{eq:advection}
\end{equation}
A first-order explicit Euler approximation gives
\begin{equation*} 
    \mathbf{u}_k=\mathbf{u}_{k-1}-\Delta t(\mathbf{u}_{k-1}\cdot\nabla)\mathbf{u}_{k-1}.
\end{equation*}
Using a first-order Taylor expansion, $f(\mathbf{x}+\mathbf{h})\approx f(\mathbf{x})+\mathbf{h}\cdot\nabla f(\mathbf{x})$, this update can be approximated as
\begin{align*}
    \mathbf{u}_{k}&=\mathbf{u}_{k-1}-\Delta t(\mathbf{u}_{k-1}\cdot\nabla)\mathbf{u}_{k-1} \\
    &\approx \mathbf{u}_{k-1}(\mathbf{x}-\Delta t\ \mathbf{u}_{k-1}(\mathbf{x})).
\end{align*}
To estimate the velocity at position $\mathbf{x}$, the previous velocity field is evaluated at the corresponding departure position, $\mathbf{x}-\Delta t\mathbf{u}_{k-1}(\mathbf{x})$. This backward tracing procedure is known as semi-Lagrangian advection, where the velocity is traced along an approximate flow trajectory to obtain the updated field.


\subsubsection{Diffusion}

The diffusion step accounts for the viscosity term, regulating velocity variations through spatial diffusion:
\begin{equation}
    \frac{\partial \mathbf{u}}{\partial t}=\nu\nabla^2\mathbf{u}.
\end{equation}
Applying implicit Euler discretization yields
\begin{equation*} 
    \mathbf{u}_{k-1}=\mathbf{u}_k-\Delta t\nu \nabla^2\mathbf{u}_k=(\mathbf{I}-\Delta t\nu\nabla^2)\mathbf{u}_k.
    \label{eq:diffusion}
\end{equation*}
The updated velocity field is obtained by solving the resulting linear system. The Laplacian $\nabla^2$ is discretized using a compact seven-point stencil on the 3D voxel grid.


\subsubsection{Pressure Projection}

The pressure is governed by
\begin{equation}
    \frac{\partial \mathbf{u}}{\partial t}= -\frac{1}{\rho}\nabla p
    \label{eq:projection}
\end{equation}
Applying Euler discretization gives
\begin{equation}
    \mathbf{u}_k=\mathbf{u}_{k-1} - \frac{\Delta t}{\rho}\nabla p.
    \label{eq:projection_velocity}
\end{equation}
Taking the divergence of both sides and rearranging yields a pressure Poisson equation:
\begin{equation*}
    p=\frac{\rho}{\Delta t}(-\nabla^2+\epsilon\mathbf{I})^{-1}(\nabla\cdot\mathbf{u}_k-\nabla\cdot\mathbf{u}_{k-1}),
    \label{eq:projection_pressure}
\end{equation*}
where $\epsilon\in\mathbb{R}_{>0}$ is a small regularization parameter introduced to improve numerical conditioning. Once the pressure is obtained, the velocity field is updated according to Eq.~\ref{eq:projection_velocity}.


In conventional incompressible Navier--Stokes formulations, the velocity field satisfies $\nabla\cdot\mathbf{u}=0$.
In Vacancy Flow, we reformulate this constraint by treating the free cells connected to the goal as distributed flow sources and the goal cell as a common sink.
Let $\Omega_f^g$ denote the set of free cells connected to the goal, with $n=|\Omega_f^g|$.
Let the divergence field be
\begin{equation}
    \nabla\cdot\mathbf{u}(\mathbf{x})=
    \begin{cases}
        q, & \mathbf{x}\in\Omega_f^g\setminus\{\mathbf{g}\},\\
        -(n-1)q, & \mathbf{x}=\mathbf{g},
    \end{cases}
    \label{eq:vacancy_divergence}
\end{equation}
where $q>0$ denotes the source rate of each non-goal free cell.
Although the prescribed local divergence is nonzero, the sources and the sink remain globally balanced.




\subsubsection{Numerical Solver and Boundary Conditions}
At the end of each iteration, boundary conditions are enforced to prevent flow from entering occupied regions.
For each goal-map pair $(\mathbf{g}, \mathcal{M})$, the numerical solver generates a target velocity field:
\begin{equation}
    \mathbf{u}^{*}=\mathcal{S}(\mathbf{g}, \mathcal{M}),
    \label{eq:solver}
\end{equation}
where $\mathcal{S}$ denotes the numerical solver. 
Fig.~\ref{fig:vacancy_flow} illustrates the overall concept and properties of Vacancy Flow.

\section{Learning Vacancy Flow}
\label{sec:learning_vacancy_flow}

\setlength{\abovedisplayskip}{5pt}
\setlength{\belowdisplayskip}{5pt}
\setlength{\abovedisplayshortskip}{3pt}
\setlength{\belowdisplayshortskip}{3pt}
\setlength{\jot}{2pt}



To overcome the computational cost of Vacancy Flow, we introduce VacFlow-Net to learn the navigational velocity field.
Given the occupancy map and target position, the network is trained to approximate the numerical solver Eq.~\ref{eq:solver} and predict the corresponding velocity field:
\begin{equation}
    \hat{\mathbf{u}}(\mathbf{x})
    =
    f_{\theta}(\mathcal{M},\mathbf{g},\mathbf{x}),
    \label{eq:network}
\end{equation}
where $\theta$ denotes the learnable network parameters.
Fig.~\ref{fig:overview} illustrates the network architecture, offline training pipeline, and online inference framework of VacFlow-Net.

\subsubsection{Training Data Generation}
The occupancy maps are generated by filling the workspace with obstacle chunks at a specified occupancy ratio. Chunk sizes are randomized within predefined bounds to avoid fragmented voxel patterns. We then use $A^*$ to check reachability from the map center to a randomly sampled goal position. Only maps with corresponding reachable goals are retained. 



\subsubsection{Network Architecture}

Given an occupancy map $\mathcal{M}\in\{0,1\}^{H\times W\times D}$ and a goal position $\mathbf{g}$, we construct an eight-channel input volume comprising occupancy, a one-hot goal map, normalized voxel coordinates, and goal-relative offsets.
The input volume is processed by a 3D U-Net with residual global self-attention at the bottleneck to capture long-range spatial interactions.

Two prediction heads operate on the decoded features.
The dense head uses a 3D convolution to predict a velocity field of dimensions $(H,W,D,3)$.
For a continuous query position $\mathbf{x}$, the query head combines interpolated spatial features with positional and goal-relative encodings and predicts the corresponding velocity vector using an MLP.

\subsubsection{Training Objective}
The network is optimized using a mean squared error (MSE) loss:
\begin{equation}
    \mathcal{L}_{\mathrm{MSE}}(\theta)
    =
    \mathbb{E}_{\mathbf{x}\sim\Omega_f}
    \left[
    \left\|
    f_{\theta}(\mathcal{M},\mathbf{g},\mathbf{x})
    -
    \mathbf{u}^{*}(\mathbf{x})
    \right\|_2^2
    \right].
    \label{eq:mse}
\end{equation}



\section{Simulation Results}
\label{sec:simulation_results}

VacFlow-Net is trained and validated on 20,000 procedurally generated 3D environments, comprising 16,000 training and 4,000 validation samples.
We evaluate Vacancy Flow and VacFlow-Net in NVIDIA Isaac Sim through two complementary experiments: global planning on known 2.5D occupancy maps and local navigation in unseen 3D environments.



\begin{figure}[t]
    \centering
    \begin{subfigure}[b]{0.48\linewidth}
        \centering
        \includegraphics[width=\linewidth]{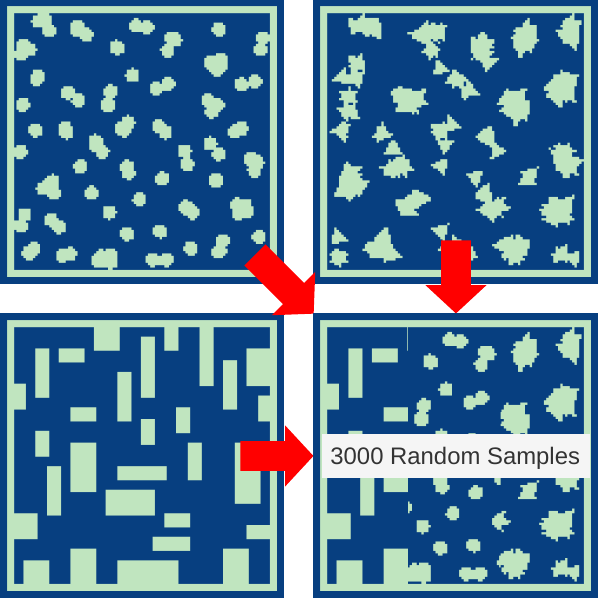}
        \caption{}
        \label{fig:isaacsim_terrains_a}
    \end{subfigure}
    \hfill
    \begin{subfigure}[b]{0.48\linewidth}
        \centering
        \includegraphics[width=\linewidth]{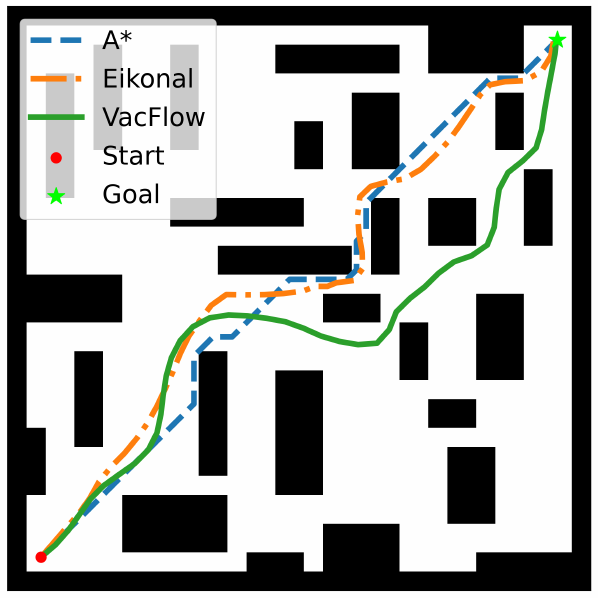}
        \caption{}
        \label{fig:isaacsim_terrains_b}
    \end{subfigure}
\caption{
(a) Examples of three procedurally generated 2.5D terrain types, with 1,000 samples per type.
(b) Comparison of global planning results on a known occupancy map.
}
    \label{fig:isaacsim_terrains}
    \vspace{-0.3cm}
\end{figure}

\begin{table}[t]
    \centering
    \small
    \setlength{\tabcolsep}{3pt}
    \resizebox{\columnwidth}{!}{%
    \begin{tabular}{@{}lccccccc@{}}
        \toprule
        Planner &
        \makecell{Avg. Cl. \\ (m) $\uparrow$} &
        \makecell{Max. Ang. \\ ($^\circ$) $\downarrow$} &
        \makecell{PL \\ (m) $\downarrow$} &
        \makecell{Time \\ (ms) $\downarrow$} &
        \makecell{FPR$_{0}$ \\ (\%) $\uparrow$} &
        \makecell{FPR$_{0.05}$ \\ (\%) $\uparrow$} &
        \makecell{FPR$_{0.10}$ \\ (\%) $\uparrow$} \\
        \midrule
        $A^*$ & 0.285 & 44.99 & 14.0 & \textbf{1.1} & \textbf{100.0} & 0.0 & 0.0 \\
        $A^*$ (.2 m infl.) & 0.356 & 54.08 & 15.3 & 1.8 & 67.4 & 67.4 & 67.4 \\
        $A^*$ (.4 m infl.) & -- & -- & -- & -- & 0.0 & 0.0 & 0.0 \\
        Eikonal & 0.336 & \textbf{21.13} & \textbf{13.4} & 17.0 & 32.8 & 27.9 & 23.5 \\
        Vacancy Flow & \textbf{0.363} & 43.66 & 14.8 & 69.1 & 83.8 & \textbf{79.1} & \textbf{73.7} \\
        VacFlow-Net & 0.351 & 43.87 & 14.9 & 3.6 & 77.2 & 71.6 & 65.5 \\
        \bottomrule
    \end{tabular}
        }
\caption{Global planning performance on identical occupancy grids with a spatial resolution of 0.2 m.
Avg. Cl., Max. Ang., PL, and FPR denote average obstacle clearance, maximum turning angle, path length, and feasible planning rate, respectively.
The best result for each metric is in bold.}
    \label{tab:global_planner}
    \vspace{-0.6cm}
\end{table}

\subsection{Global Planning Evaluation}

\subsubsection{Experimental Setup and Baselines}

For global planning evaluation, we independently generate 3,000 2.5D terrain samples in Isaac Sim, represented as $61\times61$ occupancy grids with a spatial resolution of 0.2 m.
Examples of terrains are shown in Fig.~\ref{fig:isaacsim_terrains_a}.
We compare $A^*$ with 0, 0.2, and 0.4 m obstacle inflation, Eikonal-based planning~\cite{putz2021continuous,ni2023progressive}, the numerical Vacancy Flow solver, and VacFlow-Net.
All methods operate on identical occupancy grids with the same start and goal positions.
For field-based methods, trajectories are generated by integrating their respective velocity fields using the fourth-order Runge--Kutta (RK4) method.

\subsubsection{Evaluation Metrics}

We evaluate planning performance using average obstacle clearance, maximum turning angle, path length (PL), computation time, and feasible planning rate (FPR).
Obstacle clearance is measured as the Euclidean distance from each path sample to the nearest obstacle boundary and averaged along the path.
The maximum turning angle captures the most abrupt local change in path direction.
FPR$_{\tau}$ denotes the percentage of all planning trials yielding a valid goal-reaching path with a minimum obstacle clearance of at least $\tau$ meters.
We evaluate obstacle clearance and FPR at $\tau=0$, $0.05$, and $0.10$ m using the original occupancy maps, independently of obstacle inflation during planning.

\subsubsection{Results}

Table~\ref{tab:global_planner} summarizes the global planning performance of all evaluated methods.

\textbf{Balancing Clearance, Reachability, and Directional Continuity.}
The results reveal a trade-off between obstacle clearance and planning reachability in the evaluated grid-based approaches.
While conventional $A^*$ achieves full reachability at $\tau=0$, none of its generated paths satisfies a positive clearance threshold.
Obstacle inflation improves clearance but is limited by the grid resolution: one inflation layer substantially reduces reachability, while two layers eliminate all feasible paths.

Continuous field-based planning provides an alternative to such discrete geometric restrictions.
However, despite achieving the shortest paths and smallest maximum turning angles, the Eikonal-based planner exhibits relatively low clearance and FPR, indicating that a continuous navigation field alone is insufficient to achieve clearance-aware planning.

In contrast, Vacancy Flow favors spatially open routes through distributed flow generation rather than hard geometric exclusion, as illustrated in Fig.~\ref{fig:isaacsim_terrains_b}.
Compared with $A^*$ with 0.2 m obstacle inflation, Vacancy Flow achieves greater average clearance, higher FPRs, and shorter paths while reducing the maximum turning angle by 19.3\%.
This highlights its ability to alleviate the clearance--reachability trade-off while promoting directional continuity under identical map resolution.
Nevertheless, unlike Eikonal-based guidance, Vacancy Flow does not guarantee a monotonic decrease in a scalar travel-time field.
Potential recirculation or stagnation could be mitigated through progress monitoring and adaptive replanning.

\textbf{Accelerating Numerical Flow Computation.}
VacFlow-Net largely preserves the navigation properties of the numerical Vacancy Flow, with comparable clearance, maximum turning angles, and path lengths.
Despite a reduction in FPR, learning reduces the computation time from 69.1 ms to 3.6 ms, achieving a 19.2$\times$ speedup.

\textbf{Generalization to Unseen Environments.}
The planning results indicate that VacFlow-Net retains the desired clearance-aware navigation properties in unseen environments.
To further assess generalization at the field level, we measure the cosine similarity between the predicted and numerically generated velocity vectors.
VacFlow-Net achieves comparable mean cosine similarities of $0.8818\pm0.0621$ and $0.8809\pm0.0435$ on the original validation set and the unseen Isaac Sim environments.

\subsection{Local Navigation Evaluation}

\begin{figure}[t]
    \centering
    \includegraphics[width=0.7\linewidth]{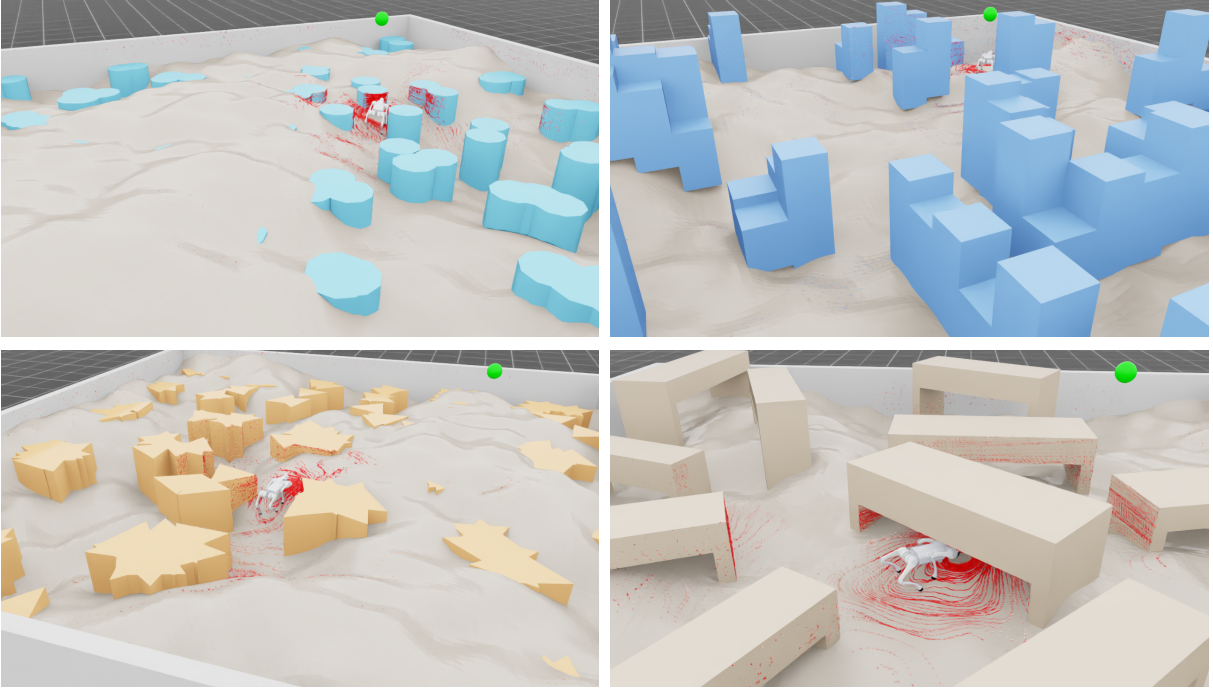}
    \caption{Examples of four procedurally generated 3D terrain types, including uneven surfaces and passages beneath overhead obstacles, with three test environments per type.}
    \label{fig:3d_terrains}
    \vspace{-0.6cm}
\end{figure}


\begin{table}[t]
    \centering
    \small
    \setlength{\tabcolsep}{3pt}
    \resizebox{\columnwidth}{!}{%
    \begin{tabular}{@{}lcccccc@{}}
        \toprule
        Planner &
        \makecell{Avg. Cl. \\ (m)} &
        \makecell{Max. Ang. \\ ($^\circ$)} &
        \makecell{Travel Dist. \\ (m)} &
        \makecell{Updates} &
        \makecell{Goals \\ Reached $\uparrow$} &
        \makecell{Completion \\ Time (s) $\downarrow$} \\
        \midrule
        Eikonal      & 1.401 & 12.33 & 1.043 & 101 & 0/12 & -- \\
        Vacancy Flow & 1.253 & 6.48  & 0.003 & 3   & 0/12 & -- \\
        VacFlow-Net  & 1.378 & 35.08 & 8.596 & 812 & 8/12 & 16.23 \\
        \bottomrule
    \end{tabular}%
    }
\caption{Local navigation performance in unseen 3D environments.
Avg. Cl., Max. Ang., and Travel Dist. denote average obstacle clearance, maximum turning angle, and traveled distance, respectively.
Trials that fail to reach the goal within 180 s are considered unsuccessful.
Completion time is averaged over successful trials only.}
    \label{tab:local_controller}
    \vspace{-0.6cm}
\end{table}



\subsubsection{Experimental Setup and Baselines}

For local navigation evaluation, we generate four types of 3D terrains with three test environments per type, as illustrated in Fig.~\ref{fig:3d_terrains}.
A Unitree Go2 is equipped with two Livox Mid-360 LiDAR sensors mounted on the front head, with one oriented upward and the other downward.
All methods rely on odometry and local observations without a pre-built global map.
Incoming point clouds are converted into a $61\times61\times61$ local occupancy grid with a voxel resolution of 0.05 m, where voxels behind observed obstacle surfaces are marked as occupied, as illustrated in Fig.~\ref{fig:overview}.
The global goal is projected onto the locally observed region to obtain a local goal.
Each navigation method generates velocity commands from the local geometry and goal.
For field-based methods, the commanded velocity averages the predicted vectors over the robot's footprint.

We compare Eikonal, the numerical Vacancy Flow solver, and VacFlow-Net under identical start and goal configurations and sensing conditions, using a shared velocity-conditioned locomotion policy trained by us.
Each method is given a time budget of 180 s to reach the goal.

\subsubsection{Evaluation Metrics}

In addition to average obstacle clearance and maximum turning angle, we report the traveled distance and the number of navigation updates.
Navigation success is measured by the number of goals reached within the execution time budget.
Completion time is averaged over successful trials only.

\subsubsection{Results}
Table~\ref{tab:local_controller} summarizes the local navigation performance in unseen 3D environments.

\textbf{Enabling Online Navigation through Flow Learning.}
Within the given execution budget, the numerical Eikonal and Vacancy Flow solvers perform only a limited number of navigation updates, with neither reaching any of the goals.
In contrast, VacFlow-Net enables substantially more frequent navigation updates and achieves considerably longer traveled distances while maintaining comparable average obstacle clearance.
It successfully reaches the goal in 8 out of 12 environments, with an average completion time of 16.23 s.
These results highlight accelerating numerical flow computations for online robot navigation in complex 3D environments.

\section{Conclusion}
\label{sec:conclusion}

We introduced Vacancy Flow, a reformulation of the Navier--Stokes equations that treats free space as distributed flow sources and the navigation goal as a common sink to promote obstacle clearance and directional continuity.
We further proposed VacFlow-Net to predict the resulting navigation fields from environmental geometry.
Global planning experiments demonstrate an improved balance between clearance, reachability, and directional continuity, while local navigation experiments highlight the practical value of flow learning for online deployment.
Our work opens up opportunities for exploiting computationally expensive physics-based navigation models for online robot navigation in complex 3D environments.

\section*{Acknowledgments}

L. Wang, S. Pan and M. Bennewitz are with the Humanoid Robots Lab, University of Bonn, Germany. Y. Luo and J. Li are with the AI Center (AIC), Inventec Corporation, Taiwan. 
S. Pan and M. Bennewitz are further affiliated with the Lamarr Institute and the Center for Robotics, Bonn. This work was partially funded by EXC-2070 – 390732324 – PhenoRob, under grant 459376902 – AID4Crops, and by the BMBF within the Robotics Institute Germany, grant No. 16ME0999.


\bibliographystyle{unsrtnat}
\bibliography{references}

@article{krusi2017driving,
  title={Driving on Point Clouds: Motion Planning, Trajectory Optimization, and Terrain Assessment in Generic Nonplanar Environments},
  author={Kr{\"u}si, Philipp and Furgale, Paul and Bosse, Michael and Siegwart, Roland},
  journal={J. Field Robot.},
  volume={34},
  number={5},
  pages={940--984},
  year={2017},
  publisher={Wiley Online Library},
}

@article{gao2019flying,
author = {Gao, Fei and Wu, William and Gao, Wei and Shen, Shaojie},
title = {Flying on Point Clouds: Online Trajectory Generation and Autonomous Navigation for Quadrotors in Cluttered Environments},
journal = {J. Field Robot.},
volume = {36},
number = {4},
pages = {710--733},
year = {2019},
}

@article{marino2024multi,
author = {Marino, Antonio and Pacchierotti, Claudio and Robuffo Giordano, Paolo},
title = {Multi-UAVs End-to-End Distributed Trajectory Generation Over Point Cloud Data},
journal = {IEEE Robot. Autom. Lett.},
year = {2024},
}

@article{han2025neupan,
author = {Han, Ruihua and Wang, Shuai and Wang, Shuaijun and Zhang, Zeqing and Chen, Jianjun and Lin, Shijie and Li, Chengyang and Xu, Chengzhong and Eldar, Yonina C. and Hao, Qi and Pan, Jia},
title = {NeuPAN: Direct Point Robot Navigation With End-to-End Model-Based Learning},
journal = {IEEE Trans. Robot.},
volume = {41},
pages = {2804--2824},
year = {2025},
}

@inproceedings{xu2025flying,
author = {Xu, Guangtong and Wu, Tianyue and Wang, Zihan and Wang, Qianhao and Gao, Fei},
title = {Flying on Point Clouds with Reinforcement Learning},
booktitle = {Proc. IEEE/RSJ Int. Conf. Intell. Robots Syst. (IROS)},
year = {2025},
}

@inproceedings{putz2021continuous,
author = {Pütz, Sebastian and Wiemann, Thomas and Kleine Piening, Malte and Hertzberg, Joachim},
title = {Continuous Shortest Paths Vector Field Navigation on 3D Triangular Meshes for Mobile Robots},
booktitle = {Proc. IEEE Int. Conf. Robot. Autom. (ICRA)},
year = {2021}
}

@inproceedings{ni2023progressive,
author = {Ni, Ruiqi and Qureshi, Ahmed H.},
title = {Progressive Learning for Physics-Informed Neural Motion Planning},
booktitle = {Proc. Robot.: Sci. Syst. (RSS)},
year = {2023},
address = {Daegu, Republic of Korea},
}

@inproceedings{ntfields2023,
author = {Ni, Ruiqi and Qureshi, Ahmed H.},
title = {NTFields: Neural Time Fields for Physics-Informed Robot Motion Planning},
booktitle = {Proc. Int. Conf. Learn. Represent. (ICLR)},
year = {2023}
}

@article{golan2017online,
author = {Golan, Yoav and Edelman, Shmil and Shapiro, Amir and Rimon, Elon},
title = {Online Robot Navigation Using Continuously Updated Artificial Temperature Gradients},
journal = {IEEE Robot. Autom. Lett.},
year = {2017},
}

@article{topology2019,
author = {Li, Baotong and Liu, Honglei and Su, Wenjun },
title = {Topology Optimization Techniques for Mobile Robot Path Planning},
journal = {Appl. Soft Comput.},
volume = {78},
pages = {528--544},
year = {2019},
}

@article{do2022heat,
author = {Do, Huy and Le, Anh Vu and Yi, Lim and Hoong, Joel Chan Cheng and Tran, Minh and Duc, Phan Van and Vu, Minh Bui and Weeger, Oliver and Mohan, Rajesh Elara},
title = {Heat Conduction Combined Grid-Based Optimization Method for Reconfigurable Pavement Sweeping Robot Path Planning},
journal = {Robot. Auton. Syst.},
volume = {152},
pages = {104063},
year = {2022},
}

@article{wan2024thermal,
author = {Wan, Shaoke and Wang, Yunlong and Qi, Pengyuan and Fang, Yuanyang},
title = {Online Navigation Method for Mobile Robot Based on Thermal Compliance},
journal = {IEEE Trans. Ind. Electron.},
volume = {71},
number = {10},
pages = {12674--12684},
year = {2024},
}

@inproceedings{hedac2026,
author={Watts, Evan and Slightam, Jonathon E. and Pangborn, Herschel C. and Fitzsimons, Kathleen and Kovalenko, Ilya},
title = {Exploration and Navigation in a Partially Observable Cluttered Environment Using Model Predictive Control and Heat Equation Driven Area Coverage},
booktitle = {Proc. IEEE Conf. Control Technol. Appl. (CCTA)},
pages = {544--549},
year = {2026},
}

@article{chen2026heatflow,
author = {Chen, J. and Liu, S.},
title = {A Two-Stage Motion Planning Algorithm Combining Geometric Heat Flow and Fine-Tuning},
journal = {IEEE Trans. Control Syst. Technol.},
year = {2026},
}

@inproceedings{fluidmechanics2014,
  author={Palm, Rainer and Driankov, Dimiter},
  booktitle={Proc. 11th Int. Conf. Informatics Control Autom. Robot. (ICINCO)}, 
  title={Fluid mechanics for path planning and obstacle avoidance of mobile robots}, 
  year={2014},
  volume={02},
  number={},
  pages={231-238},
}

@article{lau2015fluid,
author = {Lau, Darwin and Eden, Jonathan and Oetomo, Denny},
title = {Fluid Motion Planner for Nonholonomic 3-D Mobile Robots With Kinematic Constraints},
journal = {IEEE Trans. Robot.},
volume = {31},
number = {6},
year = {2015},
}

@article{yan2024auv,
author = {Yan, Xinhui and Wang, Wenke and Huang, Chuangxia and Li, Le},
title = {A New Path Planning Method for AUV Based on the Navier--Stokes Equations for Ocean Currents},
journal = {Math. Comput. Simul.},
volume = {222},
pages = {199--208},
year = {2024},
}

@article{song2026navierstokes,
author = {Song, Wenqi and Mao, Pengda and Liu, Yanjun and Quan, Quan},
title = {A Navier–Stokes-Equation-Based Virtual Tube Planning and Control Method for Robotic Swarms in Complex Environments},
journal = {IEEE Trans. Control Netw. Syst.},
volume = {13},
number = {2},
pages = {661--673},
year = {2026},
}

@inproceedings{khatib1985realtime,
    author = {Khatib, Oussama},
    title = {Real-Time Obstacle Avoidance for Manipulators and Mobile Robots},
    booktitle = {Proc. IEEE Int. Conf. Robot. Autom. (ICRA)},
    volume = {2},
    pages = {500--505},
    year = {1985},
}

@inproceedings{alhaddad2024neural,
    author = {Alhaddad, Muhammad and Mironov, Konstantin and Staroverov, Aleksey and Panov, Aleksandr},
    title = {Neural Potential Field for Obstacle-Aware Local Motion Planning},
    booktitle = {Proc. IEEE Int. Conf. Robot. Autom. (ICRA)},
    pages = {9313--9320},
    year = {2024},
}

@article{zhang2025efficient,
    author = {Zhang, Yuanpeng and Zheng, Shizhan and Xu, Chao and Cai, Shengze},
    title = {Efficient Navigation in Vortical Flows Based on Reinforcement Learning and Flow Field Prediction},
    journal = {Ocean Eng.},
    volume = {327},
    pages = {120937},
    year = {2025},
}

@book{batchelor1967introduction,
  author    = {Batchelor, George Keith},
  title     = {An Introduction to Fluid Dynamics},
  publisher = {Cambridge University Press},
  year      = {1967},
  doi       = {10.1017/CBO9780511800955}
}

\end{document}